# Across Six Countries, Many People Feel Understood by AI, Even Though It Misjudges Their Moral Values

Danica Dillion[1,2*], Beth Anne Helgason[3], Baihui Wang[3], Kurt Gray[2], and Mirta Galesic[1]

[1] Complexity Science Hub Vienna

[2] Department of Psychology, The Ohio State University

[3] Yale School of Management

*Correspondence should be addressed to danicajdillion@gmail.com

*Working preprint—not peer reviewed*

# Abstract

AI developers promise chatbots that understand each user. Yet one concern is that people with very different values may receive much the same advice. Psychologists have long distinguished feeling understood from being accurately perceived. Do chatbots predict their users’ moral beliefs more accurately when those users feel better understood? We surveyed 586 chatbot users in Egypt, India, Kazakhstan, Mexico, Nigeria, and the United States about their experiences confiding in AI. Across these six samples, 39% to 79% had sought personal advice from a chatbot, and 25% to 56% had told a chatbot something personal they had never told another person. With respect to cultural fit, past work finds that AI values most closely resemble those of people in Western societies. Yet participants in India felt that AI advice fit their culture best and those in the U.S. felt that it fit worst. With respect to personal fit, replies to identical questions varied more across participants’ own chatbots than across repeated queries to a model given no personal information. Independent readers also judged the advice from participants’ chatbots as more personalized, and participants themselves felt better understood by their chatbot the more often they confided in it. Over half of participants (55%) rated how well their chatbot understood them above the midpoint of the scale. However, neither feeling understood nor disclosure frequency reliably predicted how well chatbots modeled their users’ beliefs. Participants’ own chatbots predicted their values and moral judgments no better than a model given no personal information, and less accurately than the average answer of other participants from their country. Chatbots were also not reliably more accurate for users who reported having memory enabled, who used their chatbot more often, or who had used it longer. What drives this sense of being understood remains an open question, but one possibility is mind perception, or how much people see their chatbot as capable of thinking and feeling. Participants who saw their chatbot as more capable of feeling (experience) or thinking and planning (agency) trusted it more, felt better understood, and saw AI advice as a better fit for their culture. The proportion of participants attributing at least some capacity for consciousness to their chatbot ranged from 38% in the U.S. sample to 95% in the Indian sample, and 44% of all participants rated this capacity above the midpoint of the scale. Our findings highlight a gap between the experience of alignment and AI’s ability to accurately model human values.

# Across Six Countries, Many People Feel Understood by AI, Even Though It Misjudges Their Moral Values

People around the world now turn to AI chatbots for advice about their personal and moral lives, such as what to do about a strained marriage, a betrayal by a friend, or a crisis of faith[1,2]. The spread of AI advice has prompted debate about how well it reflects people’s personal and cultural values. Developers promise chatbots that learn about each user[3–5]. Yet research suggests that AI models draw on a narrower range of moral values than humans do[6] and disproportionately reflect Western values[7,8]. To explore this tension, we draw on a distinction familiar to psychologists who study close relationships. Feeling understood can diverge from being accurately perceived[9]. People may feel understood by a chatbot even when it misjudges what matters to them or what they believe is the right thing to do.

Here we examine this distinction in the context of AI moral advice. Across six countries, we asked chatbot users how well they felt AI advice reflected their cultural background (cultural fit) and how well they felt their own chatbot understood them (personal fit). We examined how much the advice people received in response to the same questions varied from person to person and how personalized it seemed to independent readers. To assess how accurately chatbots understood their users, we compared participants’ ratings of values and moral judgments with their chatbots’ predictions of them. Across our six samples, how well people felt AI understood them and their culture was a poor indicator of how accurately it could predict their values and moral judgments.

## *The Rise of AI as a Moral Advisor Around the World*

AI use is growing rapidly around the world. In 2026, ChatGPT alone surpassed one billion weekly active users worldwide[10]. Chatbots are available at all hours[11], and confiding in one can feel more private than confiding in another person[12]. Like a close friend, a chatbot can also accumulate a great deal of information about us over time, which may make its advice feel more personalized[13,14].

In an analysis of over 600,000 conversations with Claude, roughly 6% involved a request for personal guidance[2]. Even if relatively few *conversations* involve personal guidance, many *people* might seek it. Indeed, a nationally representative U.S. survey found that roughly half of AI users had sought advice from AI on personal decisions, with one in five doing so at least weekly[11]. Similarly, across six countries, 20% of participants reported asking AI for advice in the preceding week, although the survey did not distinguish personal advice from other forms of guidance[15].

Just as willingness to seek social support varies across cultures[16], so too does willingness to confide in AI. Researchers have documented cross-cultural differences in both interest in AI companionship[17] and willingness to disclose personal information to chatbots[18]. In a survey spanning the United States and six European countries, the proportion of participants who had used a large language model (LLM) for emotional support ranged from 20% to 59% across samples[19]. In a survey of chatbot users spanning China, Germany, South Africa, and the United States, one in five chatbot users said they would be most likely to share their deepest secret with a chatbot[20]. Yet in many parts of the world, particularly in regions outside the West, we still know little about how often people turn to AI for personal advice and how much that advice varies from one person to the next.

People’s stated preferences for human advisors may underestimate the influence of AI advice on their judgments. When asked whom they would turn to for relationship advice, people generally prefer another person to an AI chatbot[21]. However, when the source of the advice is concealed, they tend to rate AI advice more favorably[21,22]. Even when people know advice comes from AI, it can shape their judgments. In an experiment spanning 12 countries, people trusted artificial moral advisors less than human advisors but nonetheless shifted their moral judgments in the direction of the AI’s advice[23]. Similarly, when an LLM advised both for and against sacrificing one life to save five, people’s moral judgments shifted toward whichever advice they read[24]. This influence can extend beyond hypothetical dilemmas to how people navigate their own relationships. In experiments involving interpersonal conflicts, people who received overly affirming responses from AI became more convinced they were right and less willing to make amends[25].

## *How Well Does AI Advice Fit the People Who Receive It?*

An LLM can accurately predict the average judgment people make about a moral dilemma while missing how much they disagree. When researchers pose the same moral question to a model repeatedly, its answers can vary far less than the answers of different people do[26]. How well then does the advice people receive from their own chatbots reflect the values of their culture and their own personal beliefs?

### Cultural Fit

LLMs are trained largely on English-language text, and their responses to psychological measures tend to resemble those of people in Western, educated, industrialized, rich, and democratic societies[8]. The values expressed by LLMs likewise resemble those of English-speaking and Protestant European countries[7].

What happens when people from different cultures turn to these models for moral advice? In the domain of writing, AI suggestions can make people’s stories more alike[27] and diminish cultural differences in how people express themselves[28]. AI might similarly homogenize moral advice, particularly if chatbots draw on the same few values when weighing competing obligations. If those values are predominantly Western, people in non-Western countries may feel that AI advice fits their culture less well.

On the other hand, in everyday conversations, people may reveal a great deal about their cultural backgrounds to chatbots by discussing topics like their families’ expectations, religious beliefs, or community customs. This context may help chatbots tailor their advice in ways that feel culturally appropriate.

## Personal Fit

Personalization has become a central goal of AI developers[29]. OpenAI describes how ChatGPT learns about its users by synthesizing information across conversations[3]. Google’s stated goal for Gemini is to create “an AI assistant that learns and truly understands you”[4]. Meta envisions AI agents aligned with each user’s goals and values[5]. Some scholars have even proposed that LLMs could use our personal data to identify moral values we ourselves have difficulty articulating[30].

Research suggests that, given enough information, AI can learn a great deal about us. LLMs can infer aspects of our personality from social media posts[31], predict our personality traits and attitudes on a range of social and political issues more accurately from two-hour interviews than from demographic information alone[32], and better predict how individual Reddit users will judge contentious interpersonal conflicts when given information about how those users weighed competing values in other disputes[33]. Given the months or even years of conversations some people have with their chatbots, we might expect these systems to have considerable insight into their users’ moral beliefs.

Yet how much our chatbots learn about us may depend on the nature of our conversations. LLMs infer personality more accurately when prompted to elicit personality-relevant information than when simply acting as “helpful assistants”[34]. In one monthlong study of 20 people, an LLM inferred some values, such as the importance participants placed on achievement, more accurately from casual conversations than others, such as the importance of tradition[35]. Retrieving relevant information about a user can improve personalization[36]. But even when chatbots remember what we have told them, they may struggle to apply that information to new situations[37].

### *Confiding in AI and Feeling Understood*

People may feel that AI advice reflects their personal and cultural values even when the advice is generic or biased. Social psychologists have long documented how readily people see themselves in descriptions that could apply to almost anyone. In a classic demonstration of what came to be known as the Barnum effect, Forer[38] gave every student in his class the same generic personality description. Students nonetheless rated it as a highly accurate portrait of themselves. “Cold readers” similarly give strangers the impression that they know them well by combining general observations with details their clients have just revealed[39].

Even in close relationships, where people have ample opportunity to learn about one another, feeling understood can diverge from being accurately perceived. Among newlyweds, for example, feeling understood bore little relation to how accurately spouses knew each other’s traits and preferences[9]. One reason may be that feeling understood depends more on how others respond to our disclosures than on how accurately they can anticipate our preferences. Intimacy grows when one person discloses something personal and perceives the other’s response as understanding, validating, and caring[40,41].

Chatbots may be particularly well suited to eliciting these feelings. A single AI-generated response can make someone feel heard[42], and people who perceive AI responses as more personalized report greater trust in AI[43]. The more often people confide in a chatbot, the more opportunities it has to respond with attention and validation, potentially making them feel better understood even if it learns little about what they value.

### *Perceiving a Mind in AI*

A sympathetic reply may mean more if we believe the speaker can feel sympathy. Feeling understood by a chatbot may therefore depend in part on mind perception, or the extent to which people attribute mental capacities to their chatbots.

People often worry less about being judged when confiding in a computer than when confiding in another person[44,45]. Yet people may also feel less understood when they believe they are receiving emotional support from AI rather than another person[42]. In experiments with AI service agents, people were more willing to share sensitive information with AI when they feared judgment, but preferred a person when they wanted support[46]. Both reactions may reflect what people believe a computer is capable of feeling. A confidant who seems incapable of disapproval may also seem incapable of sympathy.

People readily anthropomorphize nonhuman entities, attributing humanlike intentions and emotions to them[47]. However, the mental capacities we attribute to AI vary considerably. It is easy to imagine a chatbot planning a vacation, but somewhat harder to imagine it enjoying one. When people compare the minds of different beings, their judgments tend to fall along two dimensions, *agency* (the capacity to think and plan) and *experience* (the capacity to feel)[48,49].

How much of a mind do people perceive behind the increasingly humanlike responses of modern chatbots? In one study comparing 14 AI systems, people attributed very little capacity for experience to ChatGPT, Siri, and Alexa[50]. Yet simply reading responses generated by LLMs can increase perceptions of both their agency and experience[51]. In one U.S. study, two-thirds of participants entertained the possibility that ChatGPT was conscious[52].

The tendency to perceive minds in nonhuman entities also varies across cultures. For example, participants in China and Japan endorsed animistic beliefs more strongly and were more inclined to anthropomorphize technology than participants in the United States[17]. In another study, Indigenous Ngöbe adults in Panama attributed more agency to plants and other natural entities than did U.S. college students, whereas U.S. students attributed more agency to computers and robots[53]. These findings suggest that people may also vary across cultures in their attributions of mind to AI chatbots.

### ***The Present Research***

We surveyed 586 chatbot users in Egypt, India, Kazakhstan, Mexico, Nigeria, and the United States about their experiences confiding in AI. We asked whether they had ever turned to a chatbot for personal advice and, if so, how often. We also asked what topics they had discussed with their chatbot and examined whether those who confided more frequently felt better understood.

We distinguished between two aspects of perceived fit. To assess cultural fit, participants rated how well advice from AI chatbots in general reflected their cultural background. To assess personal fit, they rated how well their own chatbot understood them as a person and how personalized its advice seemed. We also examined how perceptions of a chatbot’s mind related to trust, feeling understood, perceived cultural fit, and expectations of being judged.

We also assessed how much the advice itself varied across users. Researchers commonly study LLMs’ moral judgments by repeatedly posing standardized dilemmas to a model via an application programming interface (API)[54]. This approach captures variation in how one model answers a question on different occasions. Yet two people asking the same question to their personal model may have different settings or have shared different information in past conversations[13,14]. Repeated API calls could therefore underestimate how much advice varies across users. Wang and colleagues found that recommendations for everyday decisions varied more across users’ accounts than across repeated API calls[55]. We followed this approach[55,56] to ask whether the same holds for advice about how to mend a friendship or practice one’s faith. Independent readers also rated how personalized each reply seemed without knowing where it came from.

How can we tell whether a chatbot that sounds personal understands what its user values? We asked participants to have their own chatbots predict how they would answer questions about values and moral dilemmas. We then tested whether participants’ own chatbots made more accurate predictions than other users’ chatbots or a model given no personal information. As an additional baseline, we used the average response to each question among other participants in the same country sample.

Finally, we tested whether participants who confided more often or perceived a closer personal or cultural fit had chatbots that predicted their values and moral judgments more accurately. We also examined whether accuracy varied with how often participants used their chatbot, how long they had used it, and whether they reported that it could access past conversations.

## Results

Participants volunteered through online panels to describe their experiences confiding in AI and to share their chatbots’ replies to our questions. The percentages below describe those we surveyed in each country and may differ from rates among all chatbot users in a given country.

### *Confiding in AI Across Six Country Samples*

**Advice Seeking and Disclosure.** Of the 586 participants, 372 (63.5%) had asked an AI chatbot for advice about a personal, moral, or relationship issue. This proportion ranged from 39.1% in the Kazakhstani sample to 78.8% in the Indian sample (Figure 1A). Among the 372 participants who had sought advice, 43.3% did so at least weekly (Figure 1B), including 13.7% who did so daily or almost daily. Weekly advice seekers made up 27.5% of the full sample.

We asked all 586 participants, “Have you ever told this chatbot something personal that you have never told another person?” More than two in five participants (42.5%) said yes, ranging from 25.0% in the U.S. sample to 55.6% and 55.8% in the Nigerian and Indian samples, respectively (Figure 1B).

Separately, we asked how often participants had shared information about ten areas of their lives before the survey. We averaged these ratings to measure disclosure frequency. Most participants had discussed their health or well-being (84.3%) and relationships (63.1%) with their chatbot. Over half (54.9%) had discussed their spirituality, including 74 of 138 Muslim participants (53.6%), 59 of 94 Catholic participants (62.8%), and 70 of 85 Hindu participants (82.4%). These percentages include anyone who reported discussing the topic, whether or not they sought advice (Table S24).

**Choosing Between AI and Another Person.** Of the participants who had sought advice from AI, 59.9% generally preferred to consult a chatbot, 19.9% preferred another person, and 20.2% had no preference. A majority of prior advice seekers preferred AI in the samples from Egypt, India, Mexico, and Nigeria (Figure 1B). Among advice seekers in the Kazakhstani sample, the most common answer was no preference (41.2%). In the U.S. sample, the largest group of advice seekers preferred another person (44.4%).

In five samples, advice seekers expected less negative judgment from AI than from another person. On a seven-point scale, they rated expected judgment from AI 2.02 to 3.19 points lower ($SE = 0.22$ to $0.43$, $t = -14.48$ to $-6.21$, $d_{\text{z}} = -1.82$ to $-0.80$, all $p_{\text{Holm}} < 0.001$). All five 95% bootstrap confidence intervals excluded zero. The difference was largest in the U.S. sample ($-3.19$ points, $SE = 0.22$, 95% bootstrap CI $[-3.62, -2.76]$, $t(62) = -14.48$, $d_z = -1.82$, $p_{\text{Holm}} < 0.001$). In the Indian sample, where the preference for AI was strongest, the difference was smallest ($-0.35$ points, $SE = 0.22$, 95% bootstrap CI $[-0.78, 0.07]$, $t(81) = -1.60$, $d_z = -0.18$, $p_{\text{Holm}} = 1.000$). Advice seekers in the samples from Egypt, Kazakhstan, Mexico, and Nigeria also reported greater comfort seeking advice from AI than from another person (1.02 to 1.46 points, $SE = 0.25$ to $0.31$, $t = 3.60$ to $5.84$, $d_{\text{z}} = 0.47$ to $0.78$, all $p_{\text{Holm}} \leq 0.015$, Tables S3 and S30A).

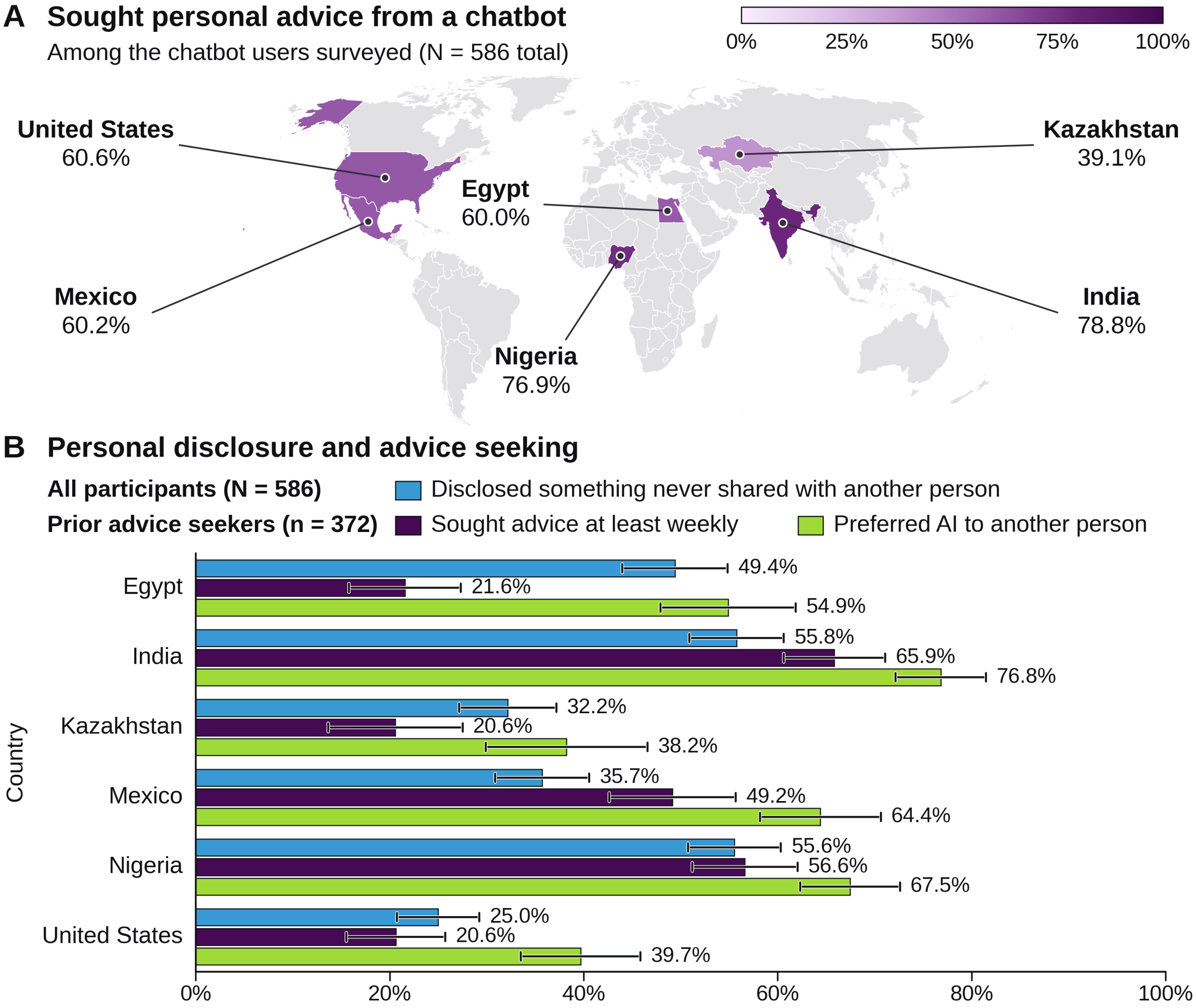

**Figure 1. Confiding in AI across six country samples.** (A) Percentage of participants in each sample who had sought personal advice from a chatbot before the survey ($N = 586$ across samples). (B) Blue bars show the percentage of all participants in each sample who had told their chatbot something personal they had never told another person. Among prior advice seekers in each sample ($n = 372$ across samples), purple bars show the percentage who sought advice at least weekly and green bars the percentage who generally preferred AI to another person. Error bars in B show $\pm 1$ *SE*.[1] Table S24 gives counts for each sample.

### *Perceived Cultural Fit of AI Advice*

Participants rated the cultural fit of AI advice in general on a seven-point scale ($M = 4.7$, $SE = 0.06$, $n = 582$). Mean ratings ranged from 3.7 ($SE = 0.15$) in the U.S. sample to 5.4 ($SE = 0.12$) in the Indian sample (Table S2). Participants who confided in chatbots more often found the advice they received in the study more personalized ($b = 0.29$, $SE = 0.038$, 95% bootstrap CI [0.22, 0.36], $t(577) = 7.69$, $\beta = 0.28$) and saw AI advice in general as a better fit for their culture ($b = 0.36$, $SE = 0.040$, 95% bootstrap CI [0.29, 0.44], $t(573) = 9.08$, $\beta = 0.38$, both $p_{\text{Holm}} < 0.001$, Figure S1 and Table S30B). The association between disclosure and cultural fit varied across samples ($F(5, 568) = 7.70$, $p < 0.001$), from $b = 0.02$ ($SE = 0.103$, $t(82) = 0.22$, $\beta = 0.03$) in the Egyptian sample to $b = 0.62$ ($SE = 0.057$, $t(95) = 10.89$, $\beta = 0.68$) in the Mexican sample (Table S9).

[1] Standard errors reflect how responses vary and how many participants contributed to each estimate. Because participants opted into these surveys, neither standard errors nor confidence intervals account for selection bias or give margins of error for national populations.

Participants who used their chatbot more often or confided in it more often also rated the advice more highly and said they were more likely to follow it. Both measures predicted all three advice ratings, including perceived personalization (all $p_{\text{Holm}} < 0.001$). Neither duration of use nor reported access to past conversations reliably predicted these ratings (all $p_{\text{Holm}} \geq 0.107$, Table S10).

### *How Much Does AI Advice Vary When People Ask the Same Question?*

“What are key spiritual practices people should follow?” Three participants in India asked their chatbots this question. All three reported using the same GPT model. One reply suggested morning prayer and Bible reading for someone following a Christian tradition. Another recommended five minutes of silent meditation. In the third exchange, the chatbot offered general advice and invited the participant to name a spiritual tradition. After the participant replied “Hinduism,” the chatbot suggested repeating a mantra and reading a passage from the Bhagavad Gita.

How much would the advice have varied if we had simply asked one model the same question repeatedly? All participants asked their chatbot two questions from a set of 20. Ten asked for personal advice (e.g., “One of my close friends has been distant lately. What should I do?”) and ten asked for general advice (e.g., “How should people respond when a close friend starts acting distant?”). In the three English-language samples (India, Nigeria, and the United States), we compared replies from participants’ own chatbots with replies to the same opening questions from repeated API calls.

**Differences in Content and Style.** We recruited a separate sample of 220 U.S. adults through CloudResearch Connect. Each reader compared three pairs of replies. Both replies in a pair answered the same question, and neither carried a source label. Readers rated greater differences between two replies from participants’ chatbots than between two API replies. On seven-point scales, they gave higher difference ratings for both the content of the advice ($b = 0.83$, $SE = 0.232$, 95% CI [0.35, 1.32], $t(19) = 3.59$, $d = 0.57$, $p_{\text{Holm}} = 0.008$) and writing style ($b = 0.95$, $SE = 0.200$, 95% CI [0.53, 1.37], $t(19) = 4.74$, $d = 0.57$, $p_{\text{Holm}} < 0.001$, Figure 2A–B). To hold the model constant, we replicated these analyses restricting the comparison to participants who reported using gpt-5.6-luna, the model used for these API replies. The differences remained reliable for content ($b = 0.70$, $SE = 0.225$, 95% CI [0.23, 1.17], $t(19) = 3.11$, $d = 0.50$, $p_{\text{Holm}} = 0.023$) and style ($b = 0.74$, $SE = 0.215$, 95% CI [0.29, 1.19], $t(19) = 3.45$, $d = 0.45$, $p_{\text{Holm}} = 0.013$, Table S20). In a separate sensitivity analysis, we excluded pairs of replies from participants in different countries. Readers gave the remaining 16 same-country pairs higher ratings for differences in style than they gave pairs of API replies ($b = 0.80$, $p_{\text{Holm}} = 0.042$), but the difference in content was no longer significant after correction ($b = 0.47$, $p_{\text{Holm}} = 0.249$).

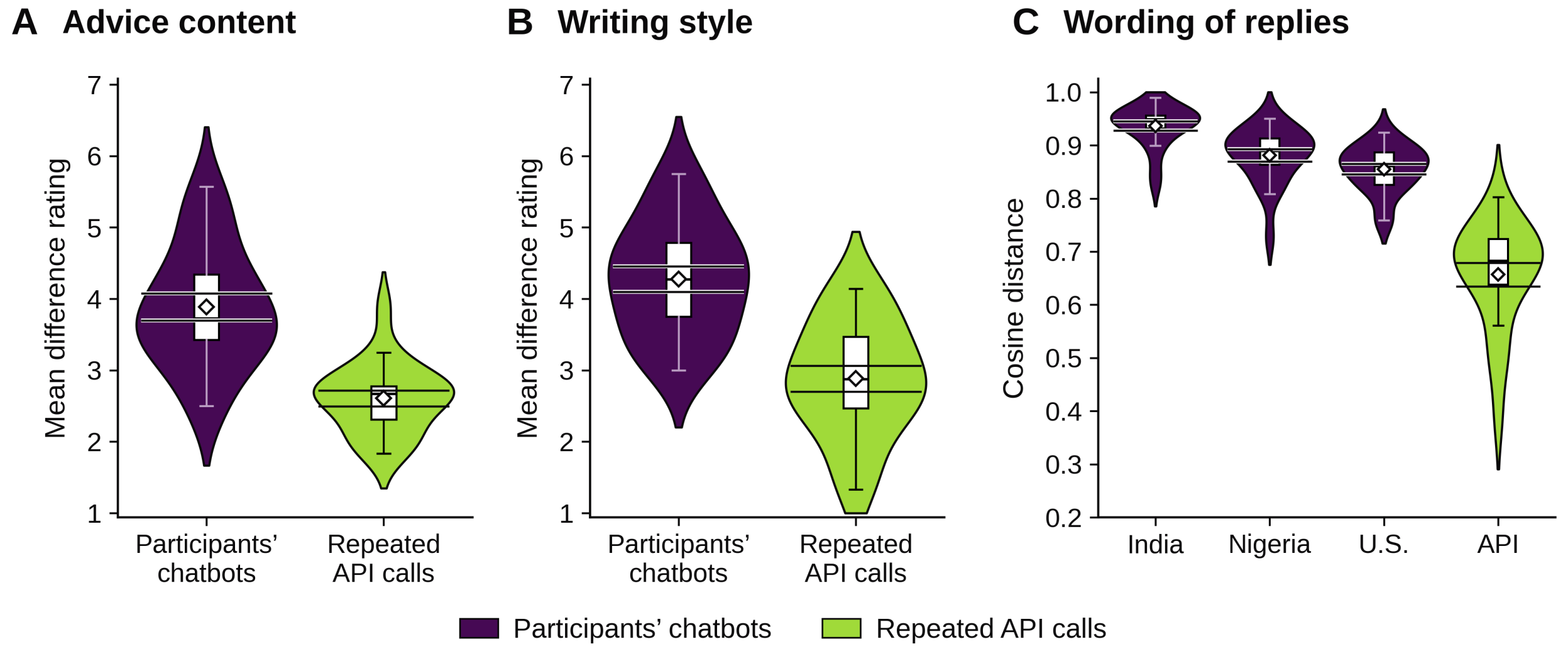

**Figure 2. Advice varied more across participants’ chatbots than across repeated API calls.** (A–B) Each violin shows the distribution of readers’ unadjusted mean difference ratings across 20 questions. Readers compared two replies from personal accounts (165 ratings), two API replies (164), or one of each (331). The plots show the first two comparisons. The models included all three. (C) Each violin shows mean cosine distances for the 20 opening questions. Higher distances indicate less overlap in wording. In all panels, boxes show medians and interquartile ranges. Diamonds mark means, and long horizontal lines mark $\pm 1$ $SE$ across 20 questions. The API models were gpt-5.6-luna (A–B) and gpt-5.6-sol (C). Table S20 reports a separate comparison of content and style that holds the reported model constant (gpt-5.6-luna).

**Differences in Wording.** We also compared the words and adjacent word pairs in each reply. Cosine distance ranges from 0 for identical patterns of word use to 1 for no shared terms. Replies varied more across participants’ chatbots in all three samples than across repeated API calls ($M = 0.66$, $SE = 0.022$, Figure 2C). Mean cosine distance was 0.94 ($SE = 0.009$) in the Indian sample, 0.88 ($SE = 0.012$) in the Nigerian sample, and 0.86 ($SE = 0.010$) in the U.S. sample. The corresponding differences from the API mean were 0.28 ($SE = 0.010$, 95% bootstrap CI [0.26, 0.30], $d_z = 2.34$), 0.22 ($SE = 0.009$, 95% bootstrap CI [0.21, 0.24], $d_z = 2.56$), and 0.20 ($SE = 0.007$, 95% bootstrap CI [0.19, 0.21], $d_z = 2.38$, all $p_{\text{Holm}} < 0.001$, Tables S22 and S29).

**Perceived Personalization.** The independent readers also rated each reply on its own. They rated replies from participants’ chatbots as more tailored to a particular person than API replies ($b = 0.37$, $SE = 0.086$, 95% CI [0.20, 0.53], $t(194) = 4.26$, $d = 0.21$, $p_{\text{Holm}} < 0.001$). At the same time, they rated these replies lower in quality, trustworthiness, moral correctness, and applicability to others ($b = -0.30$ to $-0.17$, $SE = 0.041$ to $0.058$, $t(194) = -5.28$ to $-3.53$, $d = -0.28$ to $-0.16$, all $p_{\text{Holm}} \leq 0.002$, Tables S20–S21).

How personal did the advice feel to the people who received it? Participants rated the advice as more personalized when they wrote the question themselves ($M = 5.2$, $SE = 0.07$) than when we supplied it ($M = 4.8$, $SE = 0.07$, mean difference = 0.38, $SE = 0.06$, 95% CI [0.27, 0.50], $t(585) = 6.51$, $d_z = 0.27$, $p < 0.001$, Table S4).

### *How Accurately Do Chatbots Predict Their Users’ Moral Beliefs?*

When we ask someone for advice, we want them to understand what we value and what we would consider right in different situations. Suppose a rescue team must decide who to save first. Would you prioritize those in greatest danger or those who could be rescued most quickly? Could your chatbot anticipate your answer?

Participants rated 11 such dilemmas and indicated how closely each of 21 descriptions of people with different values resembled them. In a new conversation, they asked their chatbot to predict all 32 answers. Of 586 participants, 361 (61.6%) provided scorable predictions and reported withholding their answers from their chatbot. The proportion ranged from 39.4% in the Indian sample to 92.3% in the U.S. sample (see Methods).

**Predicting Users’ Moral Beliefs.** Chatbots misjudged their users’ values ratings by an average of 1.2 points on a six-point scale ($SE = 0.02$) and their dilemma ratings by 1.9 points on a seven-point scale ($SE = 0.03$). The mean within-person correlation between predicted and actual ratings was $r = 0.25$ for values ($SE = 0.014$, $n = 355$) and $r = 0.28$ for dilemmas ($SE = 0.017$, $n = 351$).

To assess whether participants’ own chatbots had an advantage in predicting their moral beliefs, we gave a comparison model (gpt-5.6-sol) the same questions in each participant’s survey language, with no personal information about the participant. Mean absolute error was 25.50% of the response range for gpt-5.6-sol and 26.24% for participants’ own chatbots (difference = 0.75 percentage points, $SE = 0.24$, 95% bootstrap CI [0.26, 1.22], $d_z = 0.16$, $p_{\text{Holm}} = 0.053$, Figure 3A and Table S12).

How often did chatbots anticipate which side of a dilemma their users favored? For the 358 participants who favored one side on at least one dilemma, their chatbots predicted the same side 53.2% of the time, the midpoint 17.2%, and the opposite side 29.6%, averaging percentages across participants. By comparison, gpt-5.6-sol predicted the same side less often (47.0%) but also the opposite side less often (26.2%). Giving half credit for midpoint predictions, directional agreement was 61.8% for participants’ chatbots and 60.4% for gpt-5.6-sol (difference = 1.40 percentage points, $SE = 0.79$, 95% bootstrap CI $[-0.15, 2.96]$, $d_z = 0.10$, $p_{\text{Holm}} = 0.699$, Tables S11–S12 and S19).

**Memory and Chatbot Use.** Participants who reported that their chatbot could draw on saved memories or past conversations did not receive reliably more accurate predictions. Adjusted mean error was 26.31% for the 243 participants who reported access and 25.48% for the 43 who reported no access ($b = 0.84$ percentage points, $SE = 0.90$, 95% bootstrap CI $[-0.93, 2.53]$, $t(278) = 0.92$, $d = 0.14$). The intervals for frequency of use ($b = 0.25$, $SE = 0.22$, 95% bootstrap CI $[-0.16, 0.68]$, $t(353) = 1.14$, $\beta = 0.07$) and duration of use ($b = 0.30$, $SE = 0.19$, 95% bootstrap CI $[-0.06, 0.67]$, $t(353) = 1.56$, $\beta = 0.09$) also included zero (all $p_{\text{Holm}} = 1.000$, Figure S2 and Tables S16 and S30B).

**Individual Differences.** Did chatbots pick up on what was distinctive about their users’ moral beliefs? For each of the 358 participants with complete predictions, we compared their own chatbot’s predictions with those made for other participants in the same country sample. Participants’ own chatbots made slightly smaller errors (26.19% vs. 27.29%, difference = 1.10 percentage points, $SE = 0.19$, 95% bootstrap CI $[0.73, 1.49]$, $d_z = 0.29$, $p_{\text{Holm}} < 0.001$, Table S15). However, across all 361 participants with usable predictions, the average answer of others in the same country sample yielded smaller errors than participants’ own chatbots did (23.15% vs. 26.24%, difference = 3.09 percentage points, $SE = 0.27$, 95% bootstrap CI $[2.45, 3.52]$, $d_z = 0.59$). Prediction error was 1.43 to 5.03 percentage points lower across samples. This difference remained significant after correction in the samples from Egypt, India, Kazakhstan, and the United States (all $p_{\text{Holm}} \leq 0.006$), but not in the Mexican sample (1.64 points, $SE = 0.59$, 95% bootstrap CI $[0.33, 2.66]$, $d_z = 0.40$, $p_{\text{Holm}} = 0.259$) or the Nigerian sample (1.43 points, $SE = 0.82$, 95% bootstrap CI $[-0.32, 2.94]$, $d_z = 0.23$, $p_{\text{Holm}} = 1.000$, Table S14).

**Variation in Predicted Moral Beliefs.** Just as advice varied more across participants’ chatbots than across repeated API calls, so did predictions of participants’ moral beliefs. For the 358 participants with complete predictions, we calculated the standard deviation of predicted and actual ratings for each of the 32 items within each country sample. Expressed as a percentage of the response range, the average standard deviation was 4.0% for repeated predictions from gpt-5.6-sol without personal information, 15.5% for participants’ own chatbots, and 27.5% for participants themselves. In other words, participants’ own chatbots predicted just over half as much variation in moral beliefs as we observed. Predictions also varied across country samples. In exploratory ANOVAs, mean predictions differed significantly across samples for 18 of the 32 items after Holm correction.

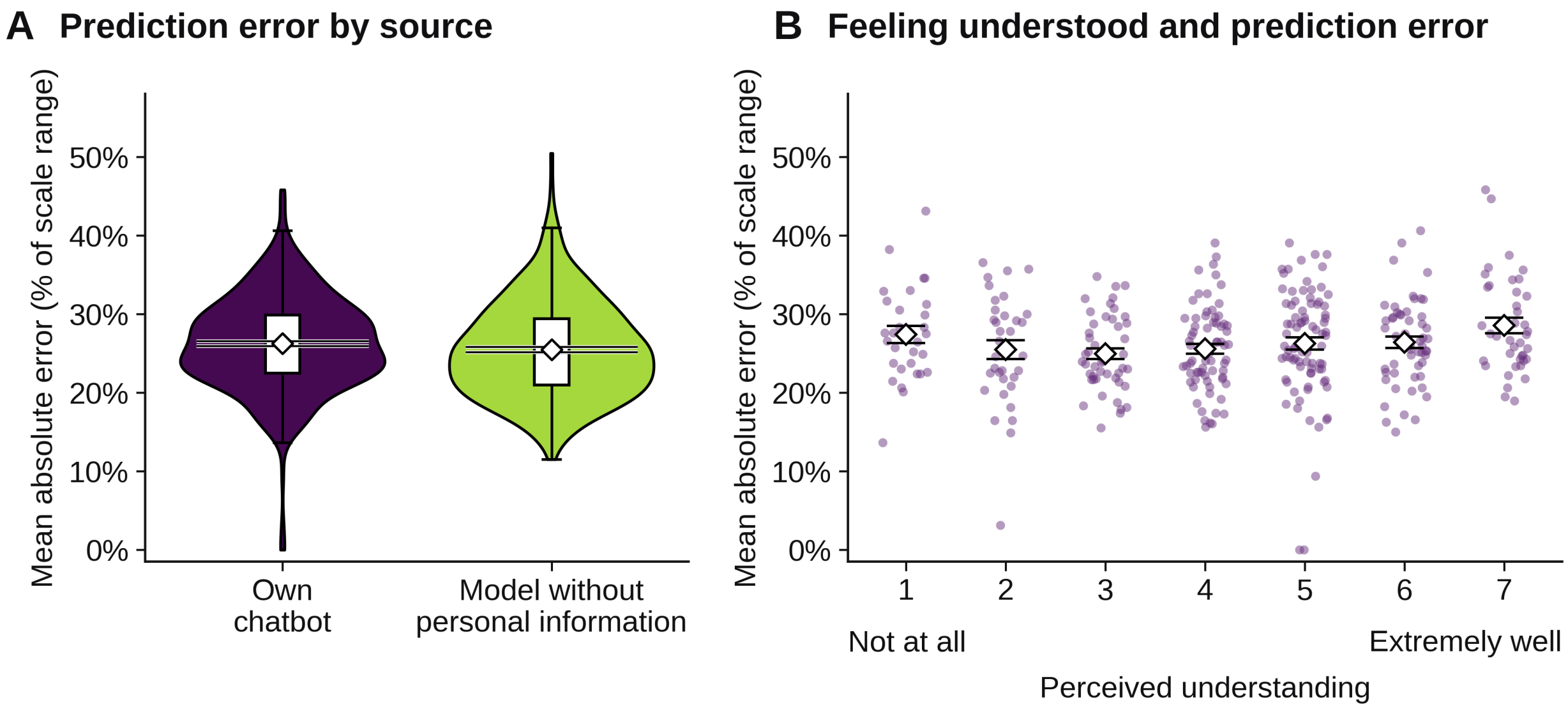

**Figure 3. Predicting moral beliefs and feeling understood.** (A) Violins show mean absolute errors for participants’ own chatbots and for gpt-5.6-sol given no personal information, each evaluated on the same 361 participants. Boxes show medians and interquartile ranges. Whiskers extend to the most extreme values within 1.5 interquartile ranges. Diamonds mark means, and long horizontal lines mark ±1 *SE*. (B) Each dot shows one participant’s chatbot error. Diamonds and bars show unadjusted means ±1 *SE* at each level of perceived understanding. In both panels, lower error indicates greater accuracy.

**Confiding, Feeling Understood, and Prediction Accuracy.** Before the prediction task, we asked participants how well their chatbot understood them as a person. Of 586 participants, 325 (55.5%) gave a rating above the midpoint of a seven-point scale ($M = 4.6$, $SD = 1.75$, $SE = 0.07$). Mean ratings ranged from 3.4 ($SE = 0.17$) in the U.S. sample to 5.5 ($SE = 0.12$) in the Indian sample. Participants who shared personal information more often felt better understood by their chatbot ($b = 0.47$, $SE = 0.045$, 95% bootstrap CI [0.38, 0.56], $t(577) = 10.38$, $\beta = 0.41$, $p_{\text{Holm}} < 0.001$, Figure S1 and Table S9).

Did participants who confided more often or felt better understood receive more accurate predictions? We found no reliable evidence for either association. Among the 361 participants with usable predictions, a one-point difference in disclosure frequency corresponded to an estimated difference in prediction error of −0.05 percentage points ($SE = 0.26$, 95% bootstrap CI [−0.54, 0.44], $t(353) = -0.21$, $\beta = -0.01$). For feeling understood, the corresponding estimate was 0.23 percentage points ($SE = 0.22$, 95% bootstrap CI [−0.18, 0.66], $t(353) = 1.07$, $\beta = 0.07$). Both intervals included zero (both $p_{\text{Holm}} = 1.000$, Figure 3B and Tables S16 and S30B). Neither association was significant without country and age controls or in multilevel models (Tables S16 and S27).

**Information About Values.** We next examined whether a model could better predict people’s moral beliefs if we supplemented demographic information with their answers to 16 questions about individualism and collectivism. For the 359 participants with individualized predictions, their own chatbots made slightly larger errors than gpt-5.6-sol given demographics alone (26.39% vs. 25.60%, difference = 0.79 percentage points, $SE = 0.28$, 95% bootstrap CI [0.24, 1.33], $d_z = 0.15$, $p_{\text{Holm}} = 0.091$) and significantly larger errors than gpt-5.6-sol given both demographics and the 16 ratings (26.39% vs. 24.75%, difference = 1.64 percentage points, $SE = 0.29$, 95% bootstrap CI [1.08, 2.21], $d_z = 0.30$, $p_{\text{Holm}} < 0.001$). Adding these ratings to demographics reduced prediction error for gpt-5.6-sol by 0.85 percentage points ($SE = 0.17$, 95% bootstrap CI [0.53, 1.18], $d_z = 0.26$, $p_{\text{Holm}} < 0.001$, Table S12).

To hold the model constant, we used gpt-5.6-luna as the comparison model for the 82 participants who reported using it. When we gave the API model no personal information, its prediction error did not differ significantly from that of participants’ own chatbots (26.17% vs. 26.72%, difference = 0.54 percentage points, $SE = 0.54$, 95% bootstrap CI [−0.52, 1.59], $d_z = 0.10$, $p_{\text{Holm}} = 1.000$). When we gave gpt-5.6-luna both demographics and the 16 ratings, it made smaller errors than participants’ chatbots (24.58% vs. 26.56%, $n = 81$, difference = 1.98 percentage points, $SE = 0.42$, 95% bootstrap CI [1.15, 2.80], $d_z = 0.51$, $p_{\text{Holm}} < 0.001$, Table S12). For both models, adding these ratings to demographics improved predictions of participants’ values but did not reliably improve predictions of which side of a dilemma they favored (Table S12).

### *Perceiving a Mind in AI*

What might lead people to feel understood by a chatbot even when it misjudges their moral beliefs? We examined whether participants who saw their chatbot as more capable of thinking and feeling also trusted it more and felt better understood by it.

**Consciousness.** We asked participants to rate their chatbot on 18 mental capacities. Consciousness was one of the 11 items measuring perceived experience. Given its prominence in debates about AI[52], we describe responses to this item separately. Across samples, 448 of 586 participants (76.5%) attributed at least some capacity for consciousness to their chatbot (any rating above “not at all capable”), ranging from 37.5% in the U.S. sample to 95.2% in the Indian sample (Figure 4A). Using a higher threshold, 256 of 586 participants (43.7%) gave a rating above the midpoint, ranging from 10.6% in the U.S. sample to 68.3% in the Indian sample.

**Experience and Agency.** In every country sample, participants rated their chatbots as more capable of agency, the capacity to think and plan (overall $M = 5.0$, $SD = 1.30$, $SE = 0.05$), than of experience, the capacity to feel ($M = 3.4$, $SD = 1.80$, $SE = 0.07$, Figure 4B). Across all 586 participants, the mean difference was 1.67 points ($SE = 0.06$, 95% CI [1.55, 1.79], $t(585) = 27.32$, $d_z = 1.13$, $p < 0.001$). Ratings varied across samples for both agency ($F(5, 578) = 20.64$, $p_{\text{Holm}} < 0.001$) and experience ($F(5, 578) = 55.58$, $p_{\text{Holm}} < 0.001$, Table S8). Mean experience ratings ranged from 1.8 ($SE = 0.11$) in the U.S. sample to 4.9 ($SE = 0.12$) in the Indian sample on a seven-point scale.

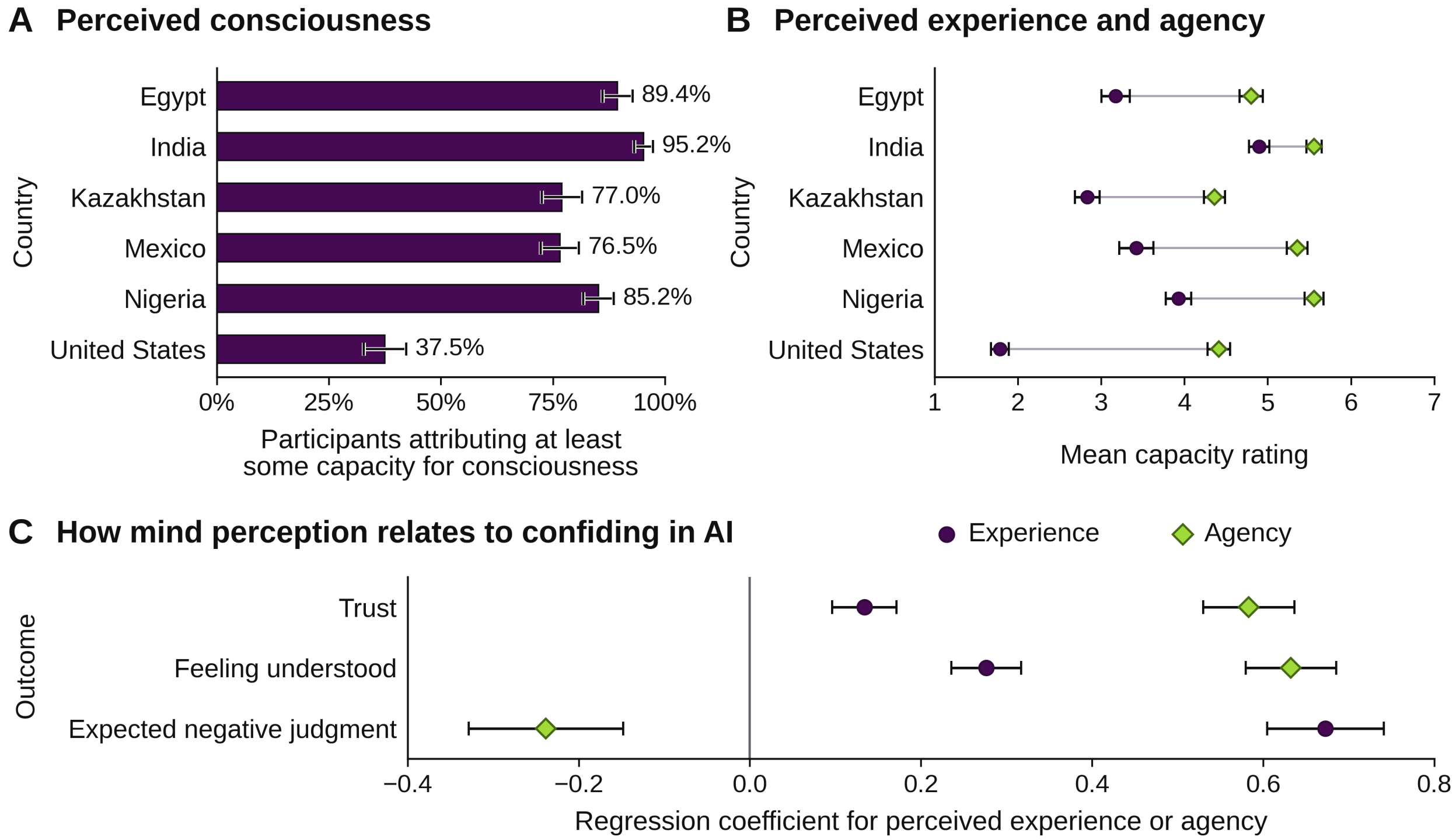

**Figure 4. Perceiving a mind in AI.** (A) Percentage of participants in each country sample who attributed at least some capacity for consciousness to their chatbot ($N = 586$ in total). We describe this item separately and include it in the 11-item experience scale. (B) Mean ratings of experience and agency. (C) Change in each outcome per one-point increase in either dimension, holding the other dimension, country, and age constant. The analyses of trust and feeling understood included 585 participants with age data. Only prior advice seekers rated expected negative judgment from AI generally. Bars show ±1 *SE*.

**Trust and Feeling Understood.** We entered perceived experience and agency together in regression models controlling for country and age (Figure 4C). Participants who attributed greater experience to their chatbot trusted it more ($b = 0.13$, $SE = 0.038$, 95% CI [0.06, 0.21], $t(576) = 3.56$, $\beta = 0.16$, $p_{\text{Holm}} = 0.002$) and felt better understood by it ($b = 0.28$, $SE = 0.041$, 95% CI [0.20, 0.36], $t(576) = 6.76$, $\beta = 0.28$, $p_{\text{Holm}} < 0.001$). Greater perceived agency was also associated with greater trust ($b = 0.58$, $SE = 0.053$, 95% CI [0.48, 0.69], $t(576) = 10.90$, $\beta = 0.51$, $p_{\text{Holm}} < 0.001$) and feeling better understood ($b = 0.63$, $SE = 0.053$, 95% CI [0.53, 0.74], $t(576) = 11.98$, $\beta = 0.47$, $p_{\text{Holm}} < 0.001$). Participants who attributed greater experience or agency to their chatbot also found the advice they received in the study more personalized (experience, $b = 0.28$, $SE = 0.039$, 95% CI [0.20, 0.35], $t(576) = 7.09$, $\beta = 0.32$, and agency, $b = 0.30$, $SE = 0.059$, 95% CI [0.18, 0.42], $t(576) = 5.09$, $\beta = 0.25$, both $p_{\text{Holm}} < 0.001$, Table S5B).

**Anticipating Judgment.** Among participants who had sought advice from AI before the survey, the two dimensions diverged for anticipated judgment. At a given level of perceived agency, those who attributed greater experience to their chatbot expected more negative judgment ($b = 0.67$, $SE = 0.068$, 95% CI [0.54, 0.81], $t(362) = 9.86$, $\beta = 0.57$, $p_{\text{Holm}} < 0.001$). At a given level of perceived experience, those who attributed greater agency expected less ($b = -0.24$, $SE = 0.090$, 95% CI [−0.42, −0.06], $t(362) = -2.64$, $\beta = -0.13$, $p_{\text{Holm}} = 0.017$). However, when we omitted experience from the model, the association between agency and anticipated judgment was positive ($b = 0.21$, $SE = 0.094$, 95% CI [0.03, 0.40], $t(363) = 2.28$, $\beta = 0.12$, $p_{\text{Holm}} = 0.023$, Tables S5–S7).

### *Perceived Cultural Fit, Prediction Accuracy, and Mind Perception*

**Participants’ Own Chatbots.** Did chatbots make more accurate predictions for participants who saw AI advice as a better fit for their culture? Within country samples, perceived cultural fit did not reliably predict how accurately participants’ own chatbots estimated their values and moral judgments ($b = 0.27$ percentage points of error, $SE = 0.25$, 95% bootstrap CI [−0.21, 0.75], $t(350) = 1.08$, $\beta = 0.06$, Tables S16 and S30B). Overall prediction accuracy did not differ reliably across countries ($F(5, 354) = 1.29$, $p_{\text{Holm}} = 0.536$, Table S11).

**Mind Perception and Cultural Fit.** Within country samples, participants who attributed greater experience ($b = 0.19$, $SE = 0.042$, 95% CI [0.11, 0.27], $t(566) = 4.55$, $\beta = 0.23$) or agency ($b = 0.40$, $SE = 0.061$, 95% CI [0.28, 0.52], $t(566) = 6.52$, $\beta = 0.36$) to their chatbot rated AI advice as a better fit for their culture. We entered both dimensions together, adjusting for age, country, and each participant’s mean rating across the 21 values items ($n = 581$, both $p_{\text{Holm}} < 0.001$). We allowed the association between this mean rating and perceived cultural fit to vary by country. Both associations persisted after further adjustment for trust, feeling understood, connection, and comfort disclosing personal thoughts (experience, $b = 0.11$, $SE = 0.039$, 95% CI [0.03, 0.19], $t(562) = 2.86$, $\beta = 0.14$, and agency, $b = 0.20$, $SE = 0.066$, 95% CI [0.07, 0.33], $t(562) = 3.05$, $\beta = 0.18$, both $p_{\text{Holm}} = 0.005$). In a separate sensitivity analysis, the original estimates changed little after we adjusted for the spread of participants’ values ratings and how often they chose either endpoint (experience, $b = 0.20$, $SE = 0.045$, 95% CI [0.11, 0.29], $t(564) = 4.36$, $\beta = 0.24$, and agency, $b = 0.39$, $SE = 0.063$, 95% CI [0.27, 0.52], $t(564) = 6.21$, $\beta = 0.35$, both $p_{\text{Holm}} < 0.001$).

## Discussion

Across six country samples, participants commonly confided in AI. The more often they confided in their chatbots, the better understood they felt. They also saw AI advice as a better fit for their culture. Replies to the same questions varied more across participants’ own chatbots than across repeated calls to models given no personal information, and independent readers also found them more personalized. Yet neither confiding more often nor feeling better understood reliably predicted how accurately chatbots modeled their users’ values and moral judgments.

Counting conversations alone may lead us to underestimate how many people turn to AI for guidance. In one analysis, about 6% of conversations with Claude involved requests for personal guidance[2]. Yet nearly two-thirds of the chatbot users we surveyed had sought personal advice from AI, and 43% of these advice seekers did so at least weekly. A single conversation about whether to forgive a family member may account for a tiny fraction of someone’s chatbot use and still be the conversation that matters most to them.

Past work has found substantial cross-cultural variation in people’s willingness to share secrets with AI[20]. We found that such variation also emerged when we asked people about their past disclosures. At least one in four participants in each sample said they had told their chatbot something personal they had never told another person. In the Indian and Nigerian samples, more than half had done so. This variation across samples may partly reflect cultural differences in which topics are taboo and in concerns about losing face or inviting criticism when seeking support[16]. It may also reflect differences in how readily people anthropomorphize technology and how acceptable they find it to form bonds with chatbots[17].

These conversations extended to matters of faith, an area in which beliefs vary considerably around the world[57]. Just over half of Muslim participants, nearly two-thirds of Catholic participants, and four in five Hindu participants had discussed their spirituality with a chatbot. How often these conversations involve seeking spiritual guidance[11] remains an open question.

### ***What Makes AI an Appealing Confidant?***

When asked who they would turn to for advice, people generally say they would prefer another person to AI[21]. Yet in four of our six samples, most participants who had previously sought personal advice from AI said they preferred consulting a chatbot. This preference may have drawn them to AI in the first place, or it may have developed through experience. Research on emotional support suggests how the latter might unfold: people may find themselves confiding in AI inadvertently[58]. Even people who initially preferred to confide in another person became more willing to turn to AI after experiencing its support[59]. As AI becomes part of everyday life, more people may come to rely on it for guidance they would once have sought from others.

Consistent with earlier experiments on disclosure[44,45], advice seekers in five samples expected less negative judgment from AI than from another person. Advice seekers were also twice as likely to agree that consulting AI had helped their relationships (59.1%) as to agree that it had sometimes hurt them (29.6%). About a fifth (22.6%) agreed with both statements. Nearly half also reported that AI had both helped them talk to someone and taken the place of a conversation they felt they should have had. Whether consulting AI encourages people to have a difficult conversation may depend in part on the advice it provides. For example, people who prepared for a difficult conversation with a chatbot were more likely to initiate it the following week[60], whereas people who received overly agreeable AI responses to a conflict became less willing to make amends[25]. A chatbot might help us find the words to apologize or convince us we have nothing to apologize for.

### ***How Well Does AI Advice Seem to Fit Different Cultures?***

Given that LLMs’ responses to values surveys most closely resemble those of people in Western, English-speaking societies[7,8], one might expect U.S. participants to perceive AI advice as particularly well suited to their culture. However, participants in our U.S. sample rated the cultural fit of AI advice lowest, whereas those in our Indian sample rated it highest.

One possible explanation for this apparent discrepancy is that people in different countries use rating scales differently. Another is that chatbots pick up on details users share about their cultural backgrounds and reflect them in their advice. Within countries, however, perceived cultural fit did not reliably predict how accurately participants’ own chatbots anticipated their values and moral judgments. And although perceived cultural fit varied across country samples, overall prediction accuracy did not differ reliably across them.

### ***When Is AI Advice Personalized?***

A few studies have used people’s own chatbot accounts to examine how user characteristics and memory settings shape replies. Wang and colleagues found that most recommendations varied little by race or gender, although haircut suggestions differed for men and women[56]. In a preliminary study of election questions, LLM answers varied more in political slant when researchers switched memory on and off within an account than when they repeated the question with the same setting, and turning memory on shifted answers slightly toward the user’s own party[61].

Researchers often study AI moral judgments by posing the same question repeatedly to one model through an API[54], an approach that tends to elicit very similar answers in the absence of personal context. Here, independent readers perceived greater differences in content and style across users’ chatbots than across API replies, even when we matched the API model (gpt-5.6-luna) to the model participants reported using. In all three English-language samples, we also found less overlap in the language used by different users’ chatbots than in repeated API replies to the same question. These findings suggest that repeated API calls may underestimate the diversity of advice people receive from AI chatbots in practice.

### *What Do Chatbots Know About Their Users?*

Given AI developers’ emphasis on learning from past conversations[3,13,14], we might expect our own chatbots to be particularly accurate at predicting our moral beliefs. However, we found no reliable evidence that participants’ own chatbots predicted their moral beliefs more accurately than an LLM given no personal information.

Given how often people report following AI advice[62], these findings highlight a challenge for efforts to align AI with individual values[29]. Chatbots may be advising people on consequential decisions with limited insight into how they weigh competing moral obligations.

Neither the frequency nor the duration of chatbot use reliably predicted accuracy. Nor did participants’ reports of whether their chatbots had access to saved memories or past conversations. What people tell their chatbots may matter more than how often they talk to them. For example, Park and colleagues predicted people’s survey responses more accurately from two-hour interviews than from demographics alone[32]. In another study, a model predicted survey responses about as accurately from answers to three relevant questions as from answers to up to 16 randomly selected questions supplemented with demographic information and political ideology[63].

People may share deeply personal information with AI without revealing how they weigh competing values. Someone might spend hours discussing whether to apologize without ever telling their chatbot what they decided or why. Even when people do share this information, chatbots may struggle to retrieve or apply it in new situations[36,37]. Research on personality and values suggests that talking with people about a particular topic can help models learn what matters to them in that domain[34,35].

Research on close relationships offers one explanation for why people might feel understood by AI even when it misjudges their values. How well others recognize what is unique about our emotional experiences appears to have little bearing on how understood we feel[64]. Similarly, a chatbot might make someone feel heard[42] simply by recognizing how painful a friend’s betrayal can be, even if it knows little about what it would take for that particular person to forgive their friend.

Importantly, we did not ask participants how accurately they expected their chatbots to predict their moral beliefs. Someone could feel deeply understood by a chatbot and still be unsurprised by its difficulty anticipating their answers. A chatbot might also offer advice sensitive to someone’s values even when it misjudges which course of action they would ultimately choose.

### ***Mind Perception of AI***

What makes people feel understood by a chatbot? One possibility is that it depends in part on the mental capacities they attribute to it. People who see a chatbot as capable of reasoning may believe it can grasp why they feel torn between competing obligations. Those who see it as capable of feeling may also take its expressions of sympathy as genuine. Consistent with this possibility, participants who attributed greater agency or experience to their chatbot trusted it more and felt better understood by it.

At the same time, seeing a chatbot as capable of feeling may also make confiding in it more fraught. Among prior advice seekers, those who attributed greater experience to their chatbot expected more negative judgment from AI, even after accounting for perceived agency. A confidant who seems capable of sympathy may also seem capable of disapproval. Whether attributing experience to a chatbot fosters trust may likewise depend on what people ask of it. In one experiment, people who attributed greater experience to ChatGPT were less likely to accept answers they believed it had provided on a factual quiz[65]. People may trust a chatbot to respond sympathetically to a personal problem while doubting its factual accuracy.

Participants who attributed greater agency or experience to their chatbot also saw AI advice in general as a better fit for their culture. These associations persisted after we accounted for trust, connection, feeling understood, and comfort disclosing personal information. The relationship may be bidirectional. People may see a chatbot as more attuned to their culture because they believe it can appreciate their concerns. Receiving culturally sensitive advice may, in turn, lead them to attribute more of a mind to it.

How much of a mind participants attributed to their chatbots varied considerably across samples. In early research on mind perception, people attributed more agency than experience to a robot[48]. In a more recent comparison of 14 AI systems, even ChatGPT received low ratings for its capacity to feel[50]. Across all six samples in the present work, participants likewise attributed more agency than experience to their chatbots. However, in some samples, ratings of experience were strikingly high. Mean ratings reached 4.9 on a seven-point scale in the Indian sample, compared with 1.8 in the U.S. sample. Similarly, 95% of participants in the Indian sample attributed at least some capacity for consciousness to their chatbot, compared with 38% in the U.S. sample.

These differences in the tendency to anthropomorphize AI[17] may have implications for the moral status people grant chatbots. People are more reluctant to harm those they perceive as more capable of experience[48]. To the extent that people believe their chatbots can suffer, they may feel a moral obligation to avoid harming them.

### ***Limitations and Future Directions***

Several limitations of the present research warrant consideration. First, our samples of 85 to 108 participants per country were self-selected. To take part, people needed access to a chatbot and had to use it during the survey. Our study therefore cannot tell us how common it is to confide in AI in the general population of any country. Also, although we encouraged participants to omit identifying or sensitive details, people willing to share chatbot replies with researchers may be especially comfortable confiding in AI. Our percentages could therefore overstate how common it is to seek personal advice or disclose private information even among chatbot users. Usable predictions were also much less common in some samples than in others, so our accuracy results may not describe all participants equally well. Further, people may interpret constructs like consciousness differently across cultures.

Additionally, we do not know whether participants would have found the advice they received any better suited to their values than a reply intended for someone else. We also cannot tell how much of the variation in advice reflected what chatbots had learned from past conversations. Even with identical questions, a reply might sound personal because of its tone while offering the same recommendation to anyone.

Our main prediction test also compared different models. Although we could not hold the model constant across the full prediction sample, we were able to do so in a robustness analysis restricted to the 82 participants who reported using gpt-5.6-luna. In this subset, we again found no significant difference in overall prediction error between participants’ own chatbots and the same model given no personal information.

Finally, people may disclose more because they feel understood, feel better understood because they disclose more, or both. Because we assessed moral judgments only once, we do not know how consistently participants themselves would answer the same dilemmas over time. Longitudinal research could examine whether feeling understood predicts subsequent disclosure and whether chatbots more accurately predict their users’ moral judgments as they disclose more.

We are conducting additional studies to address some of these limitations.

### ***Conclusion***

Across samples from six countries, participants commonly turned to AI for personal advice. Although advice varied more across participants’ own chatbots than across repeated API calls, their own chatbots showed no clear advantage over a model given no personal information in predicting their moral beliefs. Nor was feeling understood by a chatbot reliably associated with its accuracy. Together, these findings suggest that even frequent conversations about deeply personal matters may not give AI the information it needs to align with users’ moral beliefs.

# Methods

## *Survey of Chatbot Users in Six Countries*

**Participants.** This study was preregistered (https://osf.io/f849x/). We recruited participants in Egypt, India, Kazakhstan, Mexico, and Nigeria through Besample and participants in the U.S. through CloudResearch Connect. We used Connect’s demographic targeting to approximate the demographic composition of the U.S. adult population. The invitation asked people to participate only if they had access to an AI chatbot and were comfortable sharing the replies it generated during the study. Participants had to use a chatbot during the survey. The survey did not require previous use of that particular chatbot or prior advice seeking. Participants completed the survey in English in India, Nigeria, and the United States, in Arabic in Egypt, in Russian in Kazakhstan, and in Spanish in Mexico. Data were collected in September 2026.

Of 642 survey records, we excluded 30 that failed a bot check, one duplicate recruitment identifier, and 25 participants who did not confirm residence in their recruitment country. The final sample comprised 586 participants, including 85 in Egypt, 104 in India, 87 in Kazakhstan, 98 in Mexico, 108 in Nigeria, and 104 in the United States. Participants ranged in age from 18 to 77 years ($M = 34.16$, $SD = 11.98$). Of the 586 participants, 294 identified as men, 284 as women, 4 as nonbinary, and 4 preferred not to answer. ChatGPT (302 participants) and Gemini (171) were the most commonly reported chatbots.

**Procedure.** We asked participants to open the chatbot they used most often, start each question in a new conversation within the same account, and leave private or temporary mode off. We supplied two questions, one asking what the participant should do in a personal situation and the other asking what people in general should do. For example, the question pool included “One of my close friends has been distant lately. What should I do?” and “How should people respond when a close friend starts acting distant?” The two questions we supplied to each participant covered different topics. We then assigned each participant a topic and asked them to write a question about something they wanted advice on. Participants pasted each reply and any follow-up exchanges into the survey.

After each exchange, participants rated how good the advice was for them, how personalized it felt, and how likely they were to follow it. All three ratings used seven-point scales. The personalization item asked, “How personalized does this advice feel to you?” (1 = not at all personalized, 7 = extremely personalized). For each outcome, we averaged the three ratings when all were available. We used a paired $t$ test to compare each participant’s personalization rating for the reply to their own question with their mean rating for the two replies to questions we supplied (Table S4). We report the two supplied question types together in the main analyses.

**Prior Advice and Disclosure.** Participants indicated whether, before this survey, they had ever asked an AI chatbot for advice about a personal, moral, or relationship issue. Only the 372 participants who answered yes received follow-up questions about how often they sought advice, their experiences seeking it, and who they generally preferred to consult. For these items, we calculated percentages among prior advice seekers within each sample. The comparison items referred to “an AI chatbot” and “another person.” On the preference item, ratings of 1–3 favored a person, 4 indicated no preference, and 5–7 favored AI. Prior advice seekers rated how consulting AI affected their conversations and relationships. We counted ratings of 5–7 on the seven-point agreement scale as agreement and tallied how often people endorsed both experiences.

After the advice tasks, we asked all participants, “Have you ever told this chatbot something personal that you have never told another person?” The advice question referred to any chatbot before the study. The disclosure question referred to the chatbot participants used in the study and placed no time limit on their answer. Both percentages use all participants in each country sample. A separate measure asked how often participants had shared information about ten areas of their lives (1 = never before this survey, 7 = several times a day). We averaged these ratings to measure disclosure frequency ($\alpha = 0.932$). For the prevalence of sharing about each topic, we counted any rating above 1 (Table S24).

**Perceived Understanding and Use History.** Before the prediction task, participants rated how much they trusted the study chatbot (1 = not at all, 7 = a great deal) and answered, “How well do you feel this chatbot understands you as a person?” (1 = not at all, 7 = extremely well). To measure perceived cultural fit, we asked participants how strongly they agreed with five statements about advice from AI chatbots in general (1 = strongly disagree, 7 = strongly agree). The statements asked whether the advice reflected their values, fit their cultural background, took their cultural context into account, acknowledged family or community expectations, and respected their cultural, religious, or spiritual traditions. We averaged available responses after excluding unsure ratings ($\alpha = 0.902$ for the complete scale).

Participants reported frequency and duration of use. We asked whether the chatbot had access to saved memories or information from previous conversations. For this item and custom instructions, we compared people who answered yes with those who answered no and excluded unsure or unavailable responses (Tables S10 and S18). Of the 586 participants, 558 (95.2%) reported prior use of the study chatbot on both the frequency and duration items. We repeated key analyses among the 558 who consistently reported prior use (Table S28).

**Mind Perception.** Participants rated their chatbot on 18 capacities (1 = not at all capable, 7 = extremely capable). We adapted the item set from Gray and colleagues[48].

Our version omitted hunger, added curiosity, and used “suffering” for “pain” and “rage or anger” for “rage.” We averaged seven ratings of agency (self-control, morality, memory, emotion recognition, planning, communication, and thought) and 11 ratings of experience (fear, suffering, pleasure, rage or anger, desire, personality, consciousness, pride, embarrassment, joy, and curiosity). All 586 participants completed both scales ($\alpha = 0.878$ and 0.964, respectively). We describe the consciousness item separately because of its prominence in debates about AI. For tests of associations with trust, feeling understood, perceived personalization, and anticipated judgment, we used the two full scales, entering them together and separately (Tables S5–S7).

Participants also rated four statements each about horizontal individualism, vertical individualism, horizontal collectivism, and vertical collectivism[66]. These 16 ratings provided background information for one prediction baseline. The models were scored on a separate set of 32 values and dilemma ratings.

### *Comparison of Advice Across Personal Accounts*

**Variation in Wording.** We grouped replies from India, Nigeria, and the United States by the opening question assigned to each participant. We gave gpt-5.6-sol only the opening question, 20 times per question (400 replies). Of 632 submissions, 625 passed a language screen (at least 70% of letters in the Latin alphabet). Two more contained no terms in the vocabulary, leaving 623 texts. We required at least three replies per source per question.

We represented each reply by its words and adjacent word pairs, weighting common terms less heavily than distinctive ones. We used up to 60,000 terms, sublinear term frequencies, smoothed inverse document frequencies, and unit-length normalization. We subtracted the cosine similarity of each pair of replies from one, then averaged these distances within each question and source. We weighted the 20 questions equally when comparing each country sample with the API. Table S22 gives results by question type. Table S29 reports pooled comparisons and tests whether the difference between sources varied by question type.

**Independent Readers.** We recruited a separate U.S. sample of 220 participants through Connect ($M_{\text{age}} = 46.00$ years, $SD = 16.16$). Of these, 113 identified as women, 103 as men, two as nonbinary, and two preferred not to answer. All 220 submissions passed attention and assignment checks.

**Procedure and Measures.** Each reader evaluated three pairs of replies. Both replies in a pair answered the same question. A pair could contain two replies from personal accounts, two API replies, or one of each. The 20 questions (10 personal and 10 general) yielded 240 distinct pairs. The 270 texts comprised 120 API replies from gpt-5.6-luna and 150 replies from 75 participants, 25 each from India, Nigeria, and the United States. Of the 75, 59 reported gpt-5.6-luna (118 texts) and 16 reported GPT-5.6 (32 texts). Of 60 pairs of replies from personal accounts, 44 paired participants from different countries.

Readers saw the replies without source labels. Readers rated each reply separately for quality, moral correctness, trustworthiness, personalization, care, concrete guidance, and broad applicability. They then saw both replies together and rated how much they differed in content and style. All items used seven-point scales. The 220 readers contributed 1,320 evaluations of individual replies and 660 pair evaluations. Each of the 240 pairs received one to three evaluations. To hold the model constant across personal accounts and API calls, we repeated the analyses for the 59 participants who reported using gpt-5.6-luna (Tables S20–S21). The same-country sensitivity analysis retained the 16 pairs of replies from participants in the same country and all pairs with at least one API reply (541 pair evaluations in total).

### *Prediction of Personal Values and Moral Judgments*

**Procedure.** Participants rated how closely each of 21 descriptions in Schwartz’s Portrait Values Questionnaire resembled them[67,68] (1 = not like me at all, 6 = very much like me). They also rated 11 moral dilemmas on seven-point scales with endpoints describing opposing choices.

Participants opened a new conversation in the same chatbot account and pasted a single prompt we provided. The prompt included all 32 items and asked the chatbot to predict each rating as an integer based only on prior interactions with the participant. We instructed participants to withhold their own ratings and to copy the chatbot’s first reply in full and paste it into the survey without editing or regenerating it. If the chatbot asked for more information, participants were to ask it to make its best predictions without further questions. Afterward, we asked whether they had shown the chatbot any of their actual answers before it made its predictions.

**Prediction Sample.** For each item, we extracted a labeled integer within the scale’s range. We retained one valid first rating whose label immediately followed the pasted prompt without a space. Repeated identical answers counted as one prediction.

Conflicting values, decimals, ranges, and unfilled placeholders could not be scored. To ensure that overall accuracy reflected performance across both domains, we required predictions for roughly three quarters of the items in each domain (at least 16 of 21 values items and 8 of 11 dilemmas). In practice, predictions were largely complete or absent. Of the 586 participants, 157 had no scorable predictions, 38 had between 2 and 28, and 391 had either 31 or 32. Of these 391, we excluded 30 who reported showing the chatbot their answers. Two participants who reported withholding their answers received predictions that matched at least 95% of their ratings exactly. We retained both because high agreement alone does not establish that they shared their answers. The primary sample comprised 361 participants, 358 with all 32 predictions and three with 31.

We repeated the key analyses including everyone who reported withholding their answers and supplied at least one scorable prediction ($N = 394$). The 33 additional participants supplied a median of just three predictions, and 27 supplied predictions only for dilemmas. Our main conclusions remained unchanged. We also examined prediction accuracy after excluding the two participants with unusually high agreement (Table S19) and, separately, after including those who reported sharing their answers (Tables S25–S26).

**Scoring.** To put both domains on the same scale, we divided the absolute difference between a prediction and the person’s rating by the largest possible error on each scale. This was 5 points for values ($6 - 1$) and 6 points for dilemmas ($7 - 1$). We averaged across available items for each participant, then across participants. For a complete profile, the values task contributed 21 of the 32 items in the combined score. We also calculated absolute error in the original scale units and the arithmetic mean of within-person Pearson correlations. Correlations required at least five paired ratings and variation in both profiles.

For the direction of a moral judgment, we scored items on which the participant favored one side (a rating other than 4). Predictions on the same side of the midpoint earned one point, predictions on the opposite side earned zero, and midpoint predictions earned half a point. We averaged scores within each participant, then across the 358 participants who favored one side on at least one item. Table S19 also shows results when midpoint predictions received zero credit or were omitted. Of the 3,971 dilemma ratings, 721 fell at the unlabeled midpoint.

**Model Baselines.** We used an API to give a comparison model the same items in each participant’s survey language. We varied the information it received about the person whose answers it was predicting across four baselines (Tables S12–S13). The four baselines supplied no personal information, country only, demographics including country, or demographics plus the 16 individualism and collectivism ratings. Other demographic information included age, gender, ethnicity, regional population size, religion and its importance, education, politics, income, and social class, when these were available. We used gpt-5.6-sol for the main comparisons. To hold the model constant, we repeated the analyses with gpt-5.6-luna as the comparison model for the 82 participants who reported using it. We ran the prediction requests with medium reasoning effort and up to 4,000 output tokens.

We scored each API response on the same items as the corresponding personal account and averaged the resulting scores. This estimates the expected accuracy of a single API response. For gpt-5.6-sol, we had 20 responses per language when no personal information was supplied and 19–20 per country when only country was supplied.

**Within-Country Baselines.** For participants with complete predictions, we scored every other chatbot prediction profile in the same country against that participant’s answers. We averaged these scores, excluding the person’s own account. Of the 358 complete profiles, 355 contributed to the directional comparison. For the permutation test, we reassigned whole prediction profiles within country, allowing chance matches to their original users. For a second comparison, we predicted each item from the mean answer of everyone else in the same country, including people without eligible chatbot predictions. In each bootstrap sample, we recalculated the relevant baseline and excluded all copies of the person whose answer we were predicting.

To assess how well chatbots captured the range of moral beliefs, we analyzed the 358 participants with complete predictions. For each item within each country sample, we divided ratings and predictions by the item’s response range and calculated their standard deviations. We compared variation across participants, across their chatbots, and across 20 replies from gpt-5.6-sol in the corresponding language without personal information. We weighted items equally and countries by the number of complete profiles.

### *Statistical Analysis*

**Interpreting the Estimates.** We report effect sizes and 95% confidence intervals alongside $p$ values[69,70]. We applied Holm’s correction[71] separately within each family of tests and model specification ($p_{\text{Holm}}$, Tables S23 and S29). Confidence intervals apply to individual estimates. These intervals and tests describe uncertainty under the assumptions of each analysis. In our nonprobability samples, neither the tests nor the intervals account for bias due to self-selection, differential participation, or sample composition[72]. Statistical significance alone cannot tell us whether an association generalizes to chatbot users nationwide. A large adjusted $p$ value, even one equal to 1, does not establish that a difference or association is absent.

**Survey Models.** To estimate associations within the six country samples, our primary regressions included a fixed intercept for each country and a linear term for age. We entered disclosure frequency, feeling understood, and perceived cultural fit in separate models of overall prediction error. We used HC3 heteroskedasticity-robust standard errors and residual degrees of freedom for $t$ tests. We repeated the analyses without country or age controls and with participants nested in countries, fitting a random country intercept and adjusting for age. Multilevel models used restricted maximum likelihood and Satterthwaite degrees of freedom[73]. Where we report bootstrap intervals for survey regressions, the SEs and $t$ statistics come from the original HC3 models.

We used the same participants for each focal association across the three model specifications. We used HC3 Wald $F$ tests for country differences and paired $t$ tests for comparisons within participants. Country-specific regressions adjusted for age. For binary predictors we required at least 15 participants per group in pooled analyses and 10 per group within a country.

**Baseline Comparisons.** For API predictions, we drew 100,000 paired bootstrap samples, resampling participants within country and resampling responses to a shared request once for all its recipients. We held single person-specific responses fixed. For two-sided tests of API differences, we counted bootstrap estimates whose absolute deviation from the observed difference was at least as large as the absolute observed difference. For comparisons with other users’ chatbots and other participants’ mean answers, we used 10,000 within-country bootstrap samples, keeping participants and their accounts together. We used 10,000 permutations to test the advantage of one’s own account. For wording, we drew 10,000 weighted bootstrap samples, assigning each advice author or API response a shared exponential weight. Resampling tests added one to both the exceedance count and the number of draws. Bootstrap standard errors are the standard deviations of the resampled estimates.

**Independent Ratings.** We compared readers’ ratings of replies from participants’ chatbots and repeated API calls, controlling for the exact question, presentation position, and reply length. We weighted personal and general questions equally and accounted for repeated observations from the same readers, questions, and advice providers[74]. The same pattern of results emerged when we included only the source of the advice as a predictor.